\documentclass{article}
\usepackage{iclr2027_conference,times}
\usepackage[T1]{fontenc}
\usepackage[utf8]{inputenc}
\usepackage{amsmath,amssymb}
\usepackage{graphicx,booktabs,array}
\usepackage{microtype}
\usepackage[hidelinks]{hyperref}
\usepackage{url}
\graphicspath{{figures/}}
\usepackage{afterpage}
\usepackage{adjustbox}

\author{%
\begin{minipage}{\textwidth}
\centering
\normalsize\bfseries
Wei Wang$^{1,2,*}$\quad Lei Jia$^{2,*}$\quad Yang Luo$^{3,*}$\quad Jingyu Sun$^{4}$\quad Wentao BU$^{2}$\\[3pt]
EreJin$^{1}$\quad Guang Dai$^{1}$\quad Jingdong Wang$^{5}$\quad Mengmeng Wang$^{6,\dagger}$\\[8pt]
\normalfont\small
$^{1}$SGIT AI\quad $^{2}$Xi'an Jiaotong University\quad $^{3}$Harbin Institute of Technology\\[3pt]
$^{4}$Northwestern Polytechnical University\quad $^{5}$Baidu\quad $^{6}$Zhejiang University of Technology\\[6pt]
{\footnotesize \href{mailto:wwei99530@gmail.com}{\texttt{wwei99530@gmail.com}}\quad \href{mailto:mengmengwang@zju.edu.cn}{\texttt{mengmengwang@zju.edu.cn}}}\\[3pt]
\footnotesize $^{*}$Equal contribution.\qquad $^{\dagger}$Corresponding author.
\end{minipage}%
}

\iclrfinalcopy
\hypersetup{
  pdftitle={CARE-VLA: Context-Aware Retrieval of Execution Experience for Agentic VLA Planning},
  pdfauthor={Wei Wang, Lei Jia, Yang Luo, Jingyu Sun, Wentao BU, EreJin, Guang Dai, Jingdong Wang, Mengmeng Wang}
}

\title{CARE-VLA: Context-Aware Retrieval of\\[2pt]Execution Experience for Agentic VLA Planning}
\begin{document}
\maketitle
\begin{abstract}
Agentic vision--language--action (VLA) systems use external planners and execution memories to support frozen control policies. However, task- or episode-level memories do not directly align with local planning decisions, and irrelevant or redundant experience can distract the planner. We propose CARE-VLA, a training-free framework for context-aware retrieval of step-level execution experience. Its read-only multimodal bank links each primitive execution to its preceding context, outcome, and before--after observations, allowing local evidence to be retrieved across tasks and episodes. At each decision boundary, CARE-VLA filters records by execution-context compatibility, fuses task-and-context and visual rankings, and selects evidence with diverse next primitives and distinct source episodes. A compact Memory Card supplements the planner's original context without updating planner or VLA parameters. On LIBERO-Pro and RoboTwin C2R, CARE-VLA achieves success rates of 80.3\% and 61.6\%, exceeding the published Harness VLA results with the corresponding Codex planners by 8.1 and 3.6 percentage points. On LIBERO-Pro episodes successfully completed by both methods, it reduces average primitive executions by 8.9\%. These results support step-level experience retrieval for improving frozen agentic VLA planning.
\end{abstract}

\afterpage{%
    \begin{figure}[!t]
        \centering
        \includegraphics[width=1\textwidth]{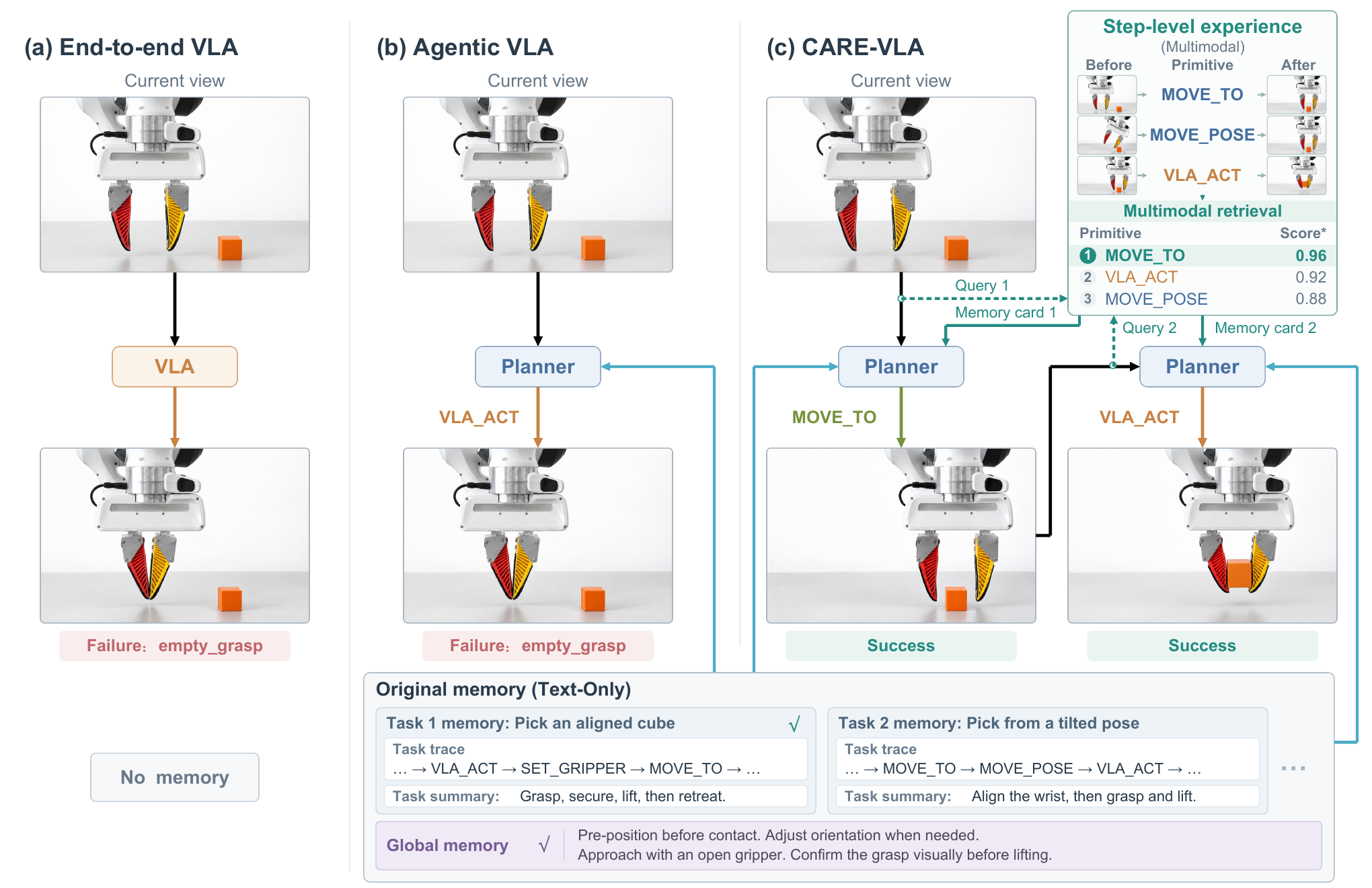}
        \caption{
            Schematic illustration of context-aware step-level experience retrieval for agentic VLA planning.
            (a) An end-to-end VLA acts directly on the current observation.
            (b) An agentic VLA adds a planner supported by task-specific traces
            and a global summary, but must infer which historical experience
            applies to the current decision. In the illustrated scenario,
            both attempt a grasp without first correcting gripper--object
            misalignment.
            (c) CARE-VLA retrieves context-compatible step-level experience
            using task semantics, execution context, and visual cues, and
            provides a Memory Card before each planning decision. The planner
            first selects MOVE\_TO to align the gripper, then queries again
            using the updated observation and feedback before invoking
            VLA\_ACT for grasping.
        }
        \label{fig:motivation}
    \end{figure}
}
\section{Introduction}

Vision--language--action (VLA) models map multimodal inputs directly to robot actions and have shown promising results in simulation and real-world manipulation~\citep{brohan2023rt2,kim2024openvla,black2025pi05}. These capabilities, however, often require substantial training data and computational resources. Changes in lighting, backgrounds, object positions, and other environmental factors can create a mismatch between deployment conditions and expert demonstrations, reducing task success and generalization. Meanwhile, advances in large language and vision-language models have enabled agents to handle increasingly complex planning and decision-making tasks. This has motivated agentic VLA frameworks such as Harness VLA~\citep{zhang2026harness} and RoboHarness~\citep{li2026roboharness}. These frameworks keep the underlying VLA frozen and introduce an external agentic harness to coordinate execution and improve deployment robustness without updating the VLA parameters.

Agentic VLA systems record execution histories and feedback as reusable memory to support later planning. Yet selecting appropriate next actions remains challenging in long-horizon tasks, particularly under environmental changes or following execution failures. With the underlying VLA frozen, better organization and use of execution experience offers a way to improve these decisions. Harness VLA maintains two types of memory. For each task, task-specific memory contains an execution trace and a task summary. Global memory provides a task-independent summary of primitive usage rules and failure diagnosis~\citep{zhang2026harness}. RoboHarness uses episode-level multimodal memory that stores past executions, success or failure outcomes, and diagnostic information for failure-aware retrieval and attribution~\citep{li2026roboharness}.

Two challenges remain in using such memories for planning. \textbf{(1) Decision-level misalignment.} Memories are mainly organized around complete tasks, episodes, or general execution knowledge, whereas the agent chooses its next action at a finer decision boundary. The planner must therefore identify which parts of a historical execution are relevant to its current decision, increasing its reasoning burden and potentially leading to suboptimal decisions. \textbf{(2) Inefficient experience retrieval.} As memory accumulates, identifying experience that is both relevant to the current decision and compatible with its execution context becomes difficult. Without suitable filtering and selection, irrelevant, context-mismatched, or redundant records can distract the planner rather than help it.

We propose \textbf{CARE-VLA} (Context-Aware Retrieval of Execution Experience for Agentic VLA), a training-free framework for retrieving step-level multimodal evidence. Splitting reference trajectories at primitive decision boundaries makes local experience independently accessible across tasks and episodes. A shared bank can therefore pool broader execution experience without requiring the planner to follow an entire historical trajectory. At each decision, context-compatibility filtering, multimodal ranking, and primitive-diverse selection produce a compact Memory Card. The bank can grow while the number of records presented to the planner remains bounded, allowing broader experience reuse without filling the context with repeated action examples.
Our main contributions are:
\begin{enumerate}
    \item We organize execution context, actions, outcomes, and before--after observations into step-level multimodal records aligned with primitive decision boundaries, enabling local experience reuse across tasks and episodes.
    \item We develop a context-aware multimodal retrieval mechanism that combines execution-context filtering, semantic and visual rank fusion, and diversity-based selection to provide compact, relevant, and complementary historical evidence for planning.
    \item We evaluate CARE-VLA on LIBERO-Pro~\citep{zhou2025liberopro} and RoboTwin C2R. Without updating planner or VLA parameters, it achieves success rates of 80.3\% and 61.6\%, respectively, exceeding the published Harness VLA results with the corresponding Codex planners by 8.1 and 3.6 percentage points.
\end{enumerate}

\section{Related Work}
\subsection{VLA Models and Agentic Planning}

Vision--language--action (VLA) models map visual observations and language instructions to robot actions. RT-2 transfers vision-language knowledge to robot control through joint training on web data and robot trajectories \citep{brohan2023rt2}. OpenVLA learns manipulation policies from diverse demonstrations \citep{kim2024openvla}, while $\pi_{0.5}$ uses heterogeneous data and tasks to improve generalization to new environments \citep{black2025pi05}.

Language-model-based planners compose robot capabilities and incorporate execution feedback. Code as Policies generates programs using perception and control APIs \citep{liang2023code}, while Inner Monologue uses environmental feedback for closed-loop planning \citep{huang2022inner}. Harness VLA extends this setup to a frozen VLA, coordinating it as a retryable primitive with analytic primitives \citep{zhang2026harness}. RoboHarness uses experience-based diagnosis and tool interventions to adjust a frozen VLA's inputs and execution flow \citep{li2026roboharness}. We follow this external planning setup and study how historical experience can support planner decisions.

\subsection{Memory Organization for Embodied Decision-Making}

Memory supports decisions that require information beyond the current observation. MemoryVLA retrieves perceptual and cognitive representations of past observations for action generation \citep{shi2026memoryvla}. MemER learns to select and track rollout keyframes, combining them with recent observations to instruct a low-level policy \citep{sridhar2025memer}. Both learn to use history within a rollout.

For cross-episode reuse, Harness VLA stores an execution trace and a task summary for each task, alongside a task-independent summary of primitive usage rules and failure diagnosis \citep{zhang2026harness}. RoboHarness stores multimodal experiences and refines diagnostic annotations through offline consolidation \citep{li2026roboharness}. Such task-level organization still requires identifying which local experience applies after perturbations or failures. We therefore organize trajectories into step-level multimodal records aligned with primitive decision boundaries. Each links the pre-decision context to the historical next primitive, its outcome, and before--after observations, enabling independent retrieval across episodes.

\subsection{Experience Retrieval and In-Context Adaptation}

Demonstrations and retrieved experience support inference-time adaptation. ICRT learns from contextual demonstrations through autoregressive trajectory modeling \citep{fu2024icrt}; RICL post-trains a VLA for in-context learning with retrieved demonstration segments \citep{sridhar2025ricl}. MAP-VLA retrieves learned stage-level soft prompts \citep{li2025mapvla}, while Dejavu uses retrieved step-level experience to condition a trained residual controller around a frozen VLA \citep{wu2026dejavu}. Our approach instead supplies primitive-level evidence to an external planner without training an additional controller or memory representation.

For external planners, Harness VLA provides task-matched structures and global rules, while RoboHarness retrieves experiences through multimodal similarity \citep{zhang2026harness,li2026roboharness}. However, similar tasks or scenes may differ in local execution state, and retrieved records may repeat the same primitive choice. We combine execution-context filtering, multimodal ranking fusion, primitive diversity, and source-episode deduplication. Retrieved actions and outcomes form a Memory Card for comparison with current observations. This requires no additional training of the planner, VLA, or memory prompts, while leaving action selection and argument grounding to the planner.

\section{Method}
\label{sec:method}

\begin{figure}[t]
    \centering
    \includegraphics[width=\textwidth]{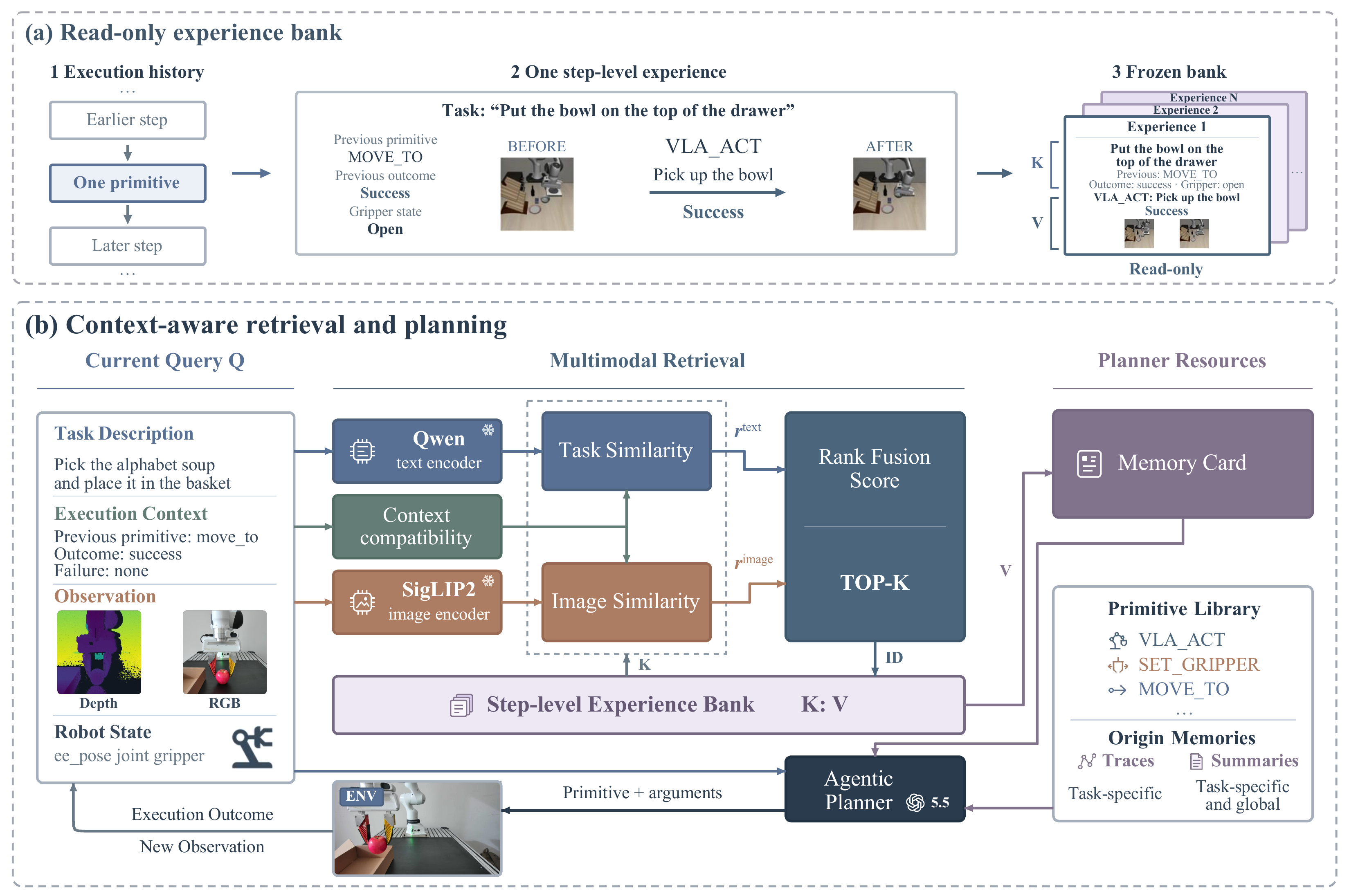}
    \caption{\textbf{Overview of CARE-VLA.}
        \textbf{(a) Step-level experience bank.}
        Reference execution histories are split into primitive-level
        transitions. Each record stores the execution context, executed
        primitive, its outcome, and before and after images in a
        read-only bank.
        \textbf{(b) Context-aware multimodal retrieval.}
        At each decision boundary, CARE-VLA filters records by
        execution-context compatibility, combines task-and-context and
        visual rankings, and applies thresholding and diversity constraints
        to select up to three records. The selected evidence forms a
        Memory Card that supplements the planner's original context.
        Primitive execution returns observations and feedback for the
        next decision.}
    \label{fig:CARE-VLA-overview}
\end{figure}

Figure~\ref{fig:CARE-VLA-overview} summarizes CARE-VLA. We first review Harness VLA's planning and execution loop, then describe experience bank construction, multimodal retrieval, and integration through a Memory Card.

\subsection{Preliminary: Planning and Execution in Harness VLA}
\label{sec:CARE-VLA-problem}

Harness VLA uses a high-level planner to complete tasks through executable primitives~\citep{zhang2026harness}. The primitive runs through its corresponding VLA or analytic implementation and returns new observations and execution feedback. For each task, its task-specific memory contains an execution trace and a task summary. Its global memory provides a task-independent summary of primitive usage rules and failure diagnosis. Together, they provide task experience and execution knowledge for planning.

Let $t$ denote a decision boundary after a primitive execution, $\ell$ the task instruction, $o_t$ the current observation, and $\mathcal H_t$ the planner's original context, including the execution history and existing memories. The frozen high-level planner $\pi_{\mathrm P}$ selects a primitive $a_t$ from a fixed library $\mathcal A$ and its executable arguments $\theta_t$:
\begin{equation}
(a_t,\theta_t)=\pi_{\mathrm P}(\ell,o_t,\mathcal H_t),\qquad a_t\in\mathcal A.
\label{eq:CARE-VLA-base-planning}
\end{equation}

Task traces and strategy summaries provide an overall reference, but the planner still needs to identify which historical steps are relevant to its current decision. CARE-VLA therefore introduces step-level retrieval between execution feedback and the next planning decision, providing relevant historical transitions through a Memory Card without changing the primitives or their implementations.

\subsection{Step-Level Multimodal Experience Bank Construction}
\label{sec:CARE-VLA-bank}

As shown in Figure~\ref{fig:CARE-VLA-overview}(a), we split
reference trajectories into primitive-level transitions to align
memory with the planner's decision granularity. Each record links the pre-execution context, executed primitive, and outcome. Retrieval operates over a shared bank across tasks and episodes, matching local execution conditions without requiring the current episode to follow an entire past action sequence.

The bank is constructed offline before evaluation and denoted by $\mathcal M=\{m_i\}_{i=1}^{M}$. Each step-level experience record is $m_i=(k_i,v_i,s_i)$, where $k_i$ is the retrieval key, $v_i$ contains historical evidence for the planner, and $s_i$ identifies the source episode and transition. The key is
\begin{equation}
k_i=(\ell_i,p_i,y_i,f_i,g_i,h_i,I_i^{\mathrm{before}}).
\end{equation}
Here, $\ell_i$ is the historical task instruction; $p_i$, $y_i$, and $f_i$ are the previous primitive, its local outcome, and failure type; $g_i$ is the gripper state; $h_i$ is the recent primitive history; and $I_i^{\mathrm{before}}$ is the agent-view image before the next action. Outcomes and failure types are taken directly from Harness VLA's primitive feedback, using the same feedback rules during bank construction and evaluation.

The value $v_i$ contains the historical next primitive $a_i$, its local outcome, the source episode's final outcome, and the before--after images. The key's outcome $y_i$ describes the situation before the historical decision, whereas the local outcome in $v_i$ describes what happened after executing $a_i$. 

The before image supports matching with the current scene, while the after image shows the scene change following the historical action. Source metadata retains episode and step identifiers for tracing records to their original executions and for deduplication during retrieval. Reference experience is collected with seeds excluded from evaluation. The bank remains read-only during evaluation, with no evaluation trajectories added. Historical execution arguments are not directly reused. The planner determines current targets and spatial arguments from live observations.

\subsection{Context-Aware Multimodal Experience Retrieval}
\label{sec:CARE-VLA-retrieval}

Figure~\ref{fig:CARE-VLA-overview}(b) illustrates the retrieval
process. At each decision boundary, we form a query from the task
instruction, current agent-view image, and execution context:
\begin{equation}
q_t=(\ell,I_t,x_t),\qquad x_t=(p_t,y_t,f_t,g_t,h_t).
\end{equation}
The query fields have the same meanings as their counterparts in the bank. Retrieval applies context filtering, two ranking routes, rank fusion and thresholding, and finally selection of a small set of experiences with different next primitives.

\paragraph{Execution-context filtering.}
Similar tasks or images do not necessarily require the same next action. For example, scenes after a successful and a failed grasp can look similar, although the next decision must account for different execution states. We retain records whose previous primitive, local outcome, and failure type match the query. Gripper states must also match when both are known. This gives the compatible set $\mathcal C_t$, within which both ranking routes operate.

\paragraph{Task-and-context ranking.}
Task semantics alone cannot distinguish different execution stages of the same task. We therefore combine task relevance with local execution-context matching. We first compute
\begin{equation}
C_i=\beta_{\mathrm{ctx}}c_i+\beta_{\mathrm{hist}}H_i+\beta_{\mathrm{fail}}F_i,
\end{equation}

where $c_i$ measures how closely the historical execution state matches
the current state, $H_i$ compares the three most recent primitives
in the query and the historical record, and $F_i$ measures whether
their failure types match. The weights are
$(\beta_{\mathrm{ctx}},\beta_{\mathrm{hist}},\beta_{\mathrm{fail}})
=(0.50,0.30,0.20)$.

Task semantic similarity is computed from instruction embeddings:
\begin{equation}
T_i=\frac{e(\ell)^\top e(\ell_i)}
{\|e(\ell)\|_2\,\|e(\ell_i)\|_2},
\end{equation}
where $e$ is the frozen Qwen3-Embedding-0.6B
encoder~\citep{zhang2025qwen3embedding}.
We combine task similarity and context matching as
\begin{equation}
U_i=\lambda T_i+(1-\lambda)C_i,
\end{equation}
where $\lambda=0.15$.
After compatibility filtering, $c_i$ and $F_i$ are constant
across eligible records, so their relative order depends on
task similarity and recent primitive history.

\paragraph{Visual ranking.}
Text and execution feedback do not fully describe scene information such as object positions and spatial relations. The second route therefore compares the current agent-view image with the historical before image:
\begin{equation}
V_i=\phi(I_t)^\top\phi(I_i^{\mathrm{before}}),
\end{equation}
where $\phi$ is a frozen SigLIP2 encoder with unit-normalized outputs~\citep{tschannen2025siglip2}. Both images use the agent view, providing scene-level visual information rather than wrist-view matching. We rank records by $U_i$ and $V_i$ separately and take the union of the top $N$ records from each route to form the candidate pool $\mathcal P_t$, with $N=12$. Ranks are computed over each route's complete compatible list before truncation. The visual route uses only before images; historical after images do not participate in ranking.

\paragraph{Rank fusion and thresholding.}
The raw scores from the two routes have different scales, so a direct weighted sum would depend on their numerical ranges. We instead combine their ranks. Let $r_i^{\mathrm{text}},r_i^{\mathrm{vis}}\in\mathbb N_+$ denote the task-and-context rank and the visual rank of record $i$, respectively. We use a normalized reciprocal-rank score~\citep{cormack2009rrf}:
\begin{equation}
\begin{gathered}
\rho(r)=\frac{c+1}{c+r},\\
S_i=(1-\alpha)\rho(r_i^{\mathrm{text}})+\alpha\rho(r_i^{\mathrm{vis}}).
\end{gathered}
\end{equation}
The constant $c$ controls rank-score decay, and $\alpha$ controls the visual weight; we set $c=10$ and $\alpha=0.5$. Records without an available historical image use the text route alone, $S_i=\rho(r_i^{\mathrm{text}})$.

Lower-ranked candidates need not be added to the planning context. For a nonempty pool $\mathcal P_t$, let $S_{\max}=\max_{m_i\in\mathcal P_t}S_i$. We retain records satisfying
\begin{equation}
\begin{gathered}
S_i\geq\tau_t,\\
\tau_t=\max(\tau_{\mathrm{abs}},S_{\max}-\Delta).
\end{gathered}
\end{equation}
Here, $\tau_{\mathrm{abs}}=0.55$ is the minimum fused-score threshold, and $\Delta=0.15$ is the maximum allowed gap from the best candidate. Together, they exclude low-scoring records while retaining alternatives close to the best match.

\paragraph{Diverse evidence selection.}
Taking the highest-scoring records directly can repeat the same next action or fill several card entries with similar steps from one trajectory. Here, the next-primitive type is identified by the historical primitive stored in the record. To preserve alternative actions and reduce repeated evidence, we scan eligible records in descending fused-score order and accept a record only if neither its next-primitive type nor its source episode has already been selected. Each next-primitive type and source episode therefore contributes at most one record. Selection stops at $K_{\max}=3$ records or when candidates are exhausted, without forcing the card to be filled. If no record qualifies, no step-level evidence is provided. 

\subsection{Memory Card and Integration with the Planning Loop}
\label{sec:CARE-VLA-integration}

CARE-VLA packages selected records into a Memory Card $\mathcal E_t$. Each entry contains the historical execution context, next primitive, and outcome, with available before--after images displayed side by side as historical observations. The card supplements Harness VLA's original context $\mathcal H_t$, including its task-specific and global memories:
\begin{equation}
\begin{gathered}
\mathcal E_t=\operatorname{Retrieve}(\mathcal M,q_t),\\
(a_t,\theta_t)=\pi_{\mathrm P}(\ell,o_t,\mathcal H_t,\mathcal E_t).
\end{gathered}
\label{eq:CARE-VLA-decision}
\end{equation}
The planner grounds its decision and arguments in the current scene; empty retrieval leaves the original context unchanged. Execution follows Harness VLA's existing path, and the returned observations and feedback form the next query. Planner and VLA parameters remain frozen, and the bank remains read-only.

\section{Experiments}
\label{sec:experiments}

\subsection{Experimental Setup}
\label{sec:experimental-setup}

\paragraph{Benchmarks.}
We evaluate CARE-VLA on LIBERO-Pro~\citep{zhou2025liberopro} and RoboTwin C2R.
LIBERO-Pro contains eight suites, each with 10 tasks evaluated
over 10 seeds per task, giving 800 episodes in total.
For RoboTwin C2R, we follow the Harness VLA protocol with
50 tasks and 5 randomized seeds per task, giving 250 episodes.
Reference experience is collected with seeds excluded from
evaluation, and the experience bank remains read-only.

\paragraph{Implementation.}
Experiments run on eight NVIDIA RTX 4090 GPUs.
CARE-VLA uses GPT-5.5 through Codex CLI, with medium reasoning
on LIBERO-Pro and xhigh reasoning on RoboTwin C2R.
These settings match the corresponding Harness VLA (Codex)
configurations. Harness VLA (CC), where CC denotes Claude Code, uses a different
planner and is included as an additional system-level comparison.
CARE-VLA retains Harness VLA's primitive implementations,
feedback rules, execution budgets, and original task-specific
and global memories. The frozen VLA backends are
$\pi_{\mathrm{RLinf}}$ on LIBERO-Pro and LingBot-VLA on RoboTwin C2R.
The planner and VLA parameters remain frozen.
Task instructions and images are encoded with frozen
\texttt{Qwen/Qwen3-Embedding-0.6B} and SigLIP2 encoders,
respectively.

\paragraph{Experience bank.}
The LIBERO-Pro bank contains 1,093 step-level records extracted
from 80 reference episodes across eight suites.
The RoboTwin bank pools \texttt{demo\_clean} reference executions from
all 50 tasks, using one non-evaluation initialization seed per task.
Both banks support retrieval across tasks and episodes.
For the experience-source study, the 1-, 4-, and 8-suite banks
use the target suite, Spat-T/S and Goal-T/S, and all eight
LIBERO-Pro suites, respectively.

\subsection{Simulation Results}
\label{sec:simulation-results}

\begin{table*}[t]
\centering
\caption{\textbf{Success rates on LIBERO-Pro (\%).}
CARE-VLA uses $10$ tasks $\times$ $10$ seeds per suite, following
Harness VLA. Baseline values are taken from the comparison
in \citet{zhang2026harness}.
Bold and underlined values indicate the best and second-best
results in each column, respectively.
-- denotes unreported results.
$\dagger$ denotes an average over the six reported suites.}
\label{tab:liberopro-final}
\small
\setlength{\tabcolsep}{4pt}
\resizebox{\textwidth}{!}{%
\begin{tabular}{lrrrrrrrrr}
\toprule
Method & Spat-T & Spat-S & Obj-T & Obj-S
& Goal-T & Goal-S & Long-T & Long-S & Overall \\
\midrule
OpenVLA~\citep{kim2024openvla}
& 0.0 & 0.0 & 0.0 & 0.0 & 0.0 & 0.0 & 0.0 & 0.0 & 0.0 \\
$\pi_0$~\citep{black2025pi0}
& 0.0 & 0.0 & 0.0 & 2.0 & 0.0 & 0.0 & 0.0 & 0.0 & 0.3 \\
$\pi_{0.5}$~\citep{black2025pi05}
& 1.0 & 20.0 & 1.0 & 17.0 & 2.0 & 38.0 & 1.0 & 8.0 & 11.0 \\
MolmoAct~\citep{lee2025molmoact}
& 0.0 & 0.0 & 0.0 & 6.0 & 0.0 & 0.0 & 6.0 & 0.0 & 1.5 \\
NORA~\citep{hung2025nora}
& 0.0 & 0.0 & 0.0 & 0.0 & 0.0 & 0.0 & 0.0 & 0.0 & 0.0 \\
X-VLA~\citep{zheng2025xvla}
& 0.0 & 0.0 & 8.0 & 2.0 & 9.0 & 1.0 & 10.0 & 0.0 & 3.8 \\
AtomVLA~\citep{sun2026atomvla}
& 1.0 & 16.0 & 0.0 & 10.0 & 11.0 & 2.0 & 9.0 & 1.0 & 6.3 \\
\midrule
Cap-X~\citep{fu2026capx}
& 14.0 & 12.0 & 18.0 & 22.0 & 17.0 & 26.0
& -- & -- & 18.2$^{\dagger}$ \\
RATS~\citep{zhang2026rats}
& 31.0 & 29.0 & 63.0 & 61.0 & 36.0 & 43.0
& -- & -- & 43.8$^{\dagger}$ \\
\midrule
$\pi_{\mathrm{RLinf}}$~\citep{yu2025rlinf}
& 42.0 & 59.0 & 71.0 & 78.0 & 45.0 & 42.0 & 49.0 & 14.0 & 50.0 \\
Harness VLA (CC)~\citep{zhang2026harness}
& \textbf{94.0} & 80.0 & 88.0 & 90.0
& \textbf{87.0} & \textbf{87.0}
& \textbf{71.0} & \textbf{62.0} & \textbf{82.4} \\
\midrule
Harness VLA (Codex)~\citep{zhang2026harness}
& 81.0 & 69.0 & \underline{94.0} & 91.0 & 75.0 & 66.0 & 52.0 & 49.0 & 72.1 \\
CARE-VLA (Codex, text-only)
& 84.0 & \underline{88.0} & \textbf{96.0} & \underline{94.0}
& 78.0 & \underline{79.0} & 59.0 & 46.0 & 78.0 \\
CARE-VLA (Codex)
& \underline{92.0} & \textbf{90.0} & 93.0 & \textbf{95.0}
& \underline{80.0} & 75.0 & \underline{62.0} & \underline{55.0} & \underline{80.3} \\
\bottomrule
\end{tabular}%
}
\end{table*}

\paragraph{LIBERO-Pro.}
With the same Codex planner configuration, CARE-VLA achieves
80.3\% overall success, compared with the 72.1\%
of Harness VLA (Codex) (Table~\ref{tab:liberopro-final}).
This improvement narrows the gap to Harness VLA (CC), which
achieves 82.4\% with a different planner.
The results support step-level experience retrieval as a way
to improve a fixed agentic VLA system without updating
planner or VLA parameters.

\begin{table}[t]
\centering
\caption{\textbf{Success rates on RoboTwin C2R (\%).}
Q and H denote results reported by \citet{qwenrobotmanip2026}
(Hard setting) and \citet{zhang2026harness}, respectively.
CARE-VLA uses 50 tasks $\times$ 5 randomized seeds (250 episodes),
following Harness VLA; external rows retain their source protocols.
Bold marks the best reported result.}
\label{tab:robotwin-c2r}
\small
\setlength{\tabcolsep}{8pt}
\begin{tabular}{llr}
\toprule
Method & Source & Success rate \\
\midrule
GR00T-N1.7 & Q & 20.7 \\
$\pi_{0.5}$ & Q & 47.9 \\
StarVLA & Q & 10.6 \\
Qwen-RobotManip & Q & 62.6 \\
Qwen-RobotManip-Context & Q & \textbf{69.4} \\
\midrule
LingBot-VLA & H & 50.4 \\
Harness VLA (Codex) & H & 58.0 \\
Harness VLA (CC) & H & 58.4 \\
\midrule
CARE-VLA (Codex) & This work & 61.6 \\
\bottomrule
\end{tabular}
\end{table}

\paragraph{RoboTwin C2R.}
With the same frozen LingBot-VLA backend, CARE-VLA achieves
61.6\% success, exceeding the reported Harness VLA (Codex)
and Harness VLA (CC) by 3.6 and 3.2 percentage points,
respectively (Table~\ref{tab:robotwin-c2r}).
These gains support experience reuse within the same agentic
execution framework on a second benchmark, without additional
planner or VLA training.

\subsection{Ablation Studies}
\label{sec:ablation-studies}

All ablations use the same task--seed pairs, planner,
thresholds, and remaining settings, changing only the
factor under study.

\paragraph{Visual information.}
CARE-VLA (text-only) removes visual ranking ($\alpha=0$) and
historical Card images, retaining only the top $N$ task-and-context
candidates. The bank, thresholds, diversity constraints, and live
planner observations remain unchanged. Success drops from 80.3\%
to 78.0\% (Table~\ref{tab:liberopro-final}), supporting the combined
value of visual retrieval and historical images; their individual
contributions are not separately isolated.

\paragraph{Broader experience reuse.}
Step-level records allow local evidence to be pooled across
tasks and episodes. We evaluate this use case by expanding
the bank from the target suite to Spat-T/S and Goal-T/S,
then to all eight suites, while retaining the same
three-record Card limit and retrieval settings.
Average success rises from 79.8\% to 81.8\% and 84.3\%
(Table~\ref{tab:retrieval-ablations}).
This trend shows that broader and larger experience banks can
improve planning under a fixed Card limit. The study evaluates
the joint benefit of expanded coverage and experience volume.

\paragraph{Primitive diversity.}
Removing next-primitive diversity lowers average success
from 84.3\% to 72.5\%, while retaining source-episode
deduplication and a budget of at most three records
(Table~\ref{tab:retrieval-ablations}).
This supports selecting diverse next-primitive evidence
rather than relying solely on retrieval scores.

\begin{table}[!tbp]
\centering
\caption{\textbf{Experience sources and primitive diversity.}
Success rates (\%) on Spat-T/S and Goal-T/S.
Overall is the average across these four suites.
All methods use the Codex planner.
All CARE-VLA settings retain source-episode deduplication
and select at most three records.
Only the w/o diversity variant removes next-primitive diversity.}
\label{tab:retrieval-ablations}
\small
\setlength{\tabcolsep}{4pt}
\begin{adjustbox}{max width=\linewidth}
\begin{tabular}{lrrrrr}
\toprule
Method / Setting & Spat-T & Spat-S & Goal-T & Goal-S & Overall \\
\midrule
Harness VLA (Codex)
& 81.0 & 69.0 & 75.0 & 66.0 & 72.8 \\
\midrule
CARE-VLA: 1-suite bank
& 87.0 & 81.0 & \textbf{81.0} & 70.0 & 79.8 \\
CARE-VLA: 4-suite bank
& 91.0 & 87.0 & 77.0 & 72.0 & 81.8 \\
CARE-VLA: 8-suite bank, w/o diversity
& 84.0 & 73.0 & 72.0 & 61.0 & 72.5 \\
CARE-VLA: 8-suite bank, full
& \textbf{92.0} & \textbf{90.0} & 80.0
& \textbf{75.0} & \textbf{84.3} \\
\bottomrule
\end{tabular}
\end{adjustbox}
\end{table}

\subsection{Efficiency}
\label{sec:efficiency}

Historical runs record a decision-weighted mean retrieval-core
latency of 93.2\,ms over 10,553 decisions, including visual encoder
requests. This documents roughly 0.1\,s per decision in those
configurations. CARE-VLA reduces average primitive executions by
8.9\% on the 548 LIBERO-Pro task--seed pairs solved by both methods.

\begin{table}[!htbp]
\centering
\caption{\textbf{Real-robot results.}
Task columns report successful trials out of 20 evaluations.
Overall reports the average success rate across the three tasks.}
\label{tab:real-robot}
\small
\setlength{\tabcolsep}{8pt}
\begin{tabular}{lcccc}
\toprule
Method & Apple & Banana & Milk & Overall \\
\midrule
Fine-tuned $\pi_{0.5}$ & 13/20&  10/20 & 9/20 & 53.3\%\\
Harness VLA (Codex) & 16/20 & 14/20 & 14/20 & 73.3\%\\
CARE-VLA (Codex)& 19/20 & 17/20 & 15/20 & 85.0\%\\
\bottomrule
\end{tabular}
\end{table}

\begin{figure}[!htbp]
\centering
\begin{minipage}[t]{0.32\linewidth}
\centering
\IfFileExists{figures/apple.jpg}{%
  \includegraphics[
    width=\linewidth,
    height=3cm,
    keepaspectratio
  ]{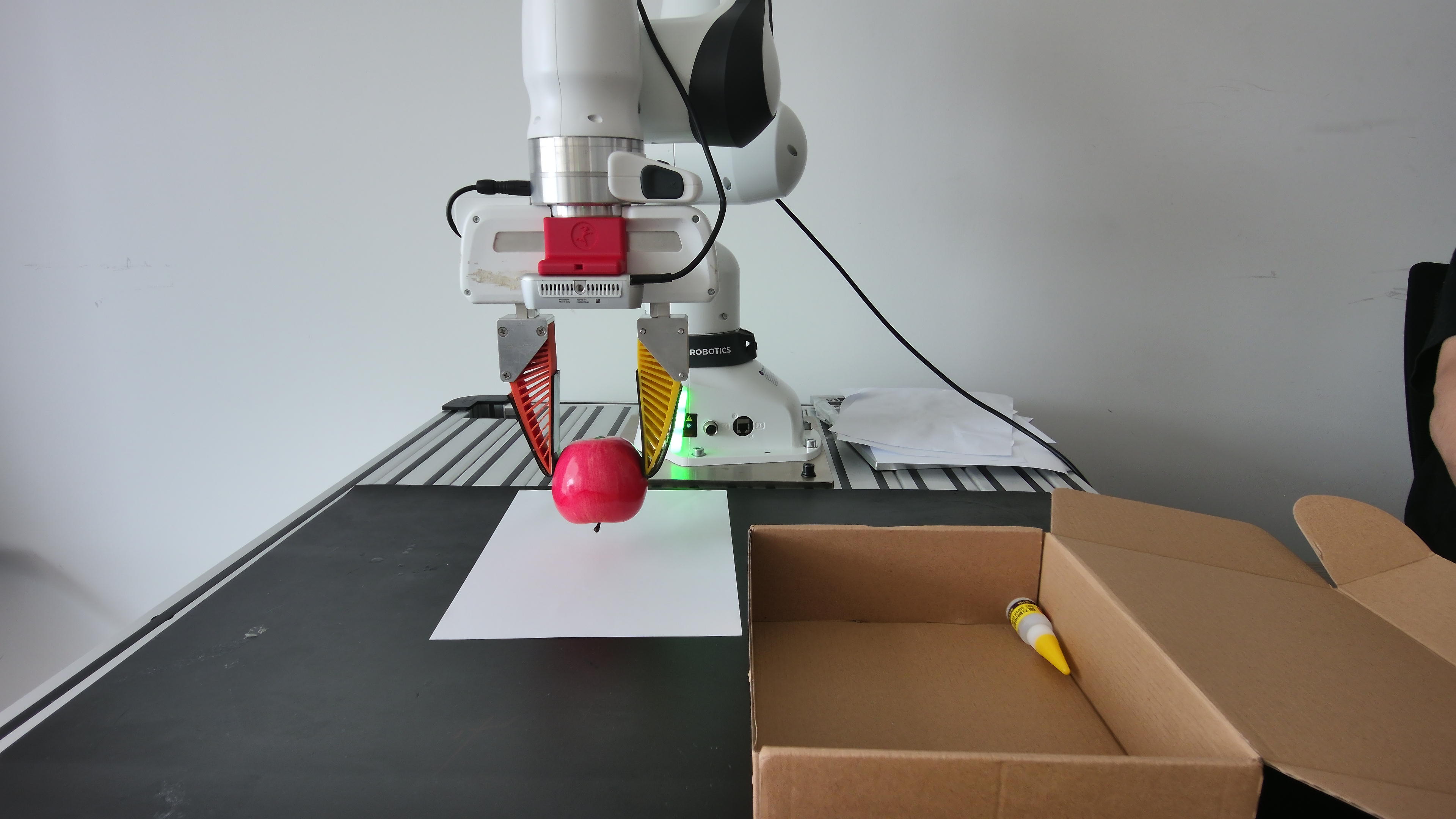}%
}{%
  \fbox{%
    \parbox[c][3cm][c]{
      \dimexpr\linewidth-2\fboxsep-2\fboxrule\relax
    }{\centering Apple task image}%
  }%
}
\par\smallskip
{\small (a) Pick and place apple}
\end{minipage}\hfill
\begin{minipage}[t]{0.32\linewidth}
\centering
\IfFileExists{figures/banana.jpg}{%
  \includegraphics[
    width=\linewidth,
    height=3cm,
    keepaspectratio
  ]{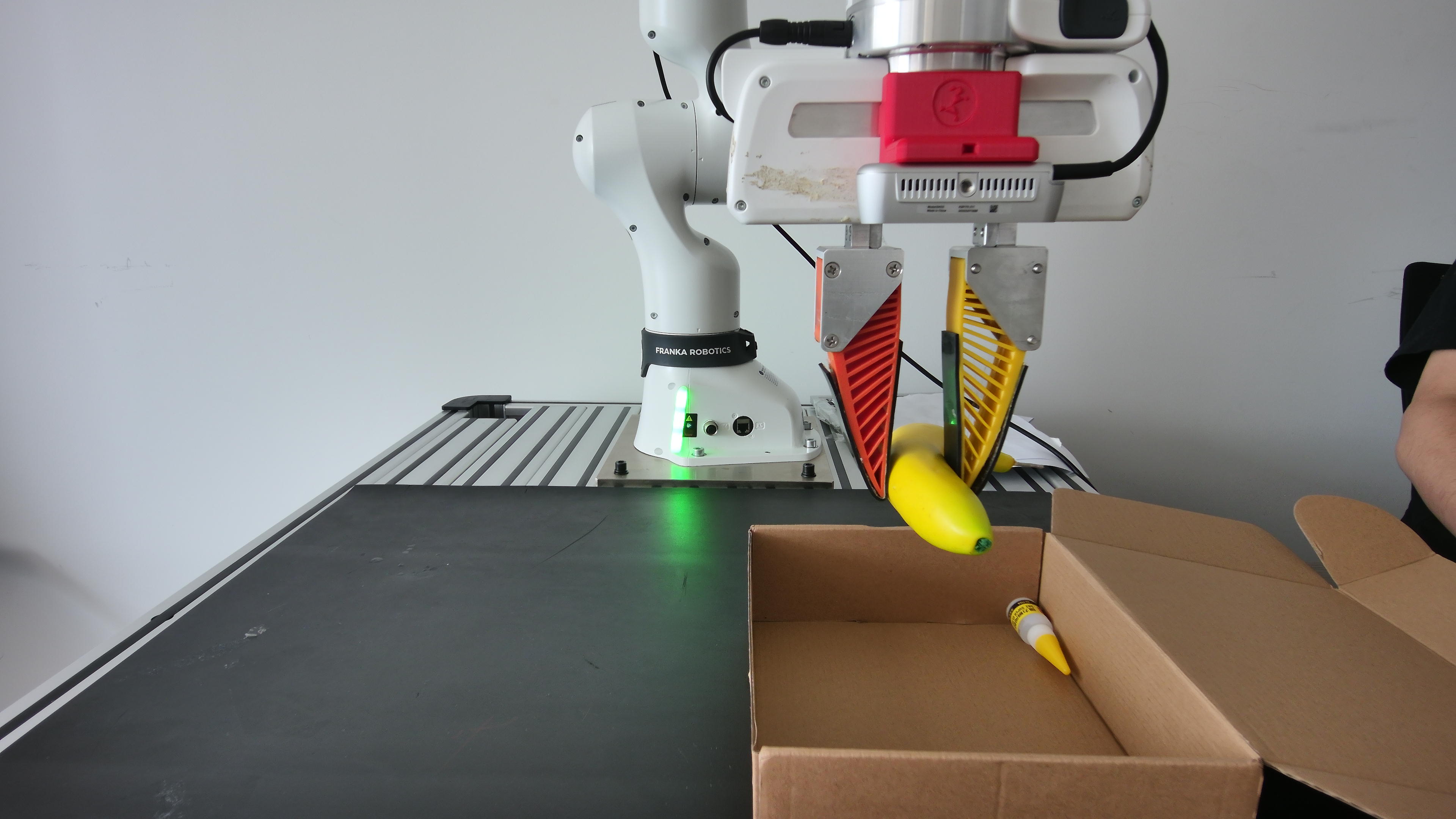}%
}{%
  \fbox{%
    \parbox[c][3cm][c]{
      \dimexpr\linewidth-2\fboxsep-2\fboxrule\relax
    }{\centering Banana task image}%
  }%
}
\par\smallskip
{\small (b) Pick and place banana}
\end{minipage}\hfill
\begin{minipage}[t]{0.32\linewidth}
\centering
\IfFileExists{figures/milk.jpg}{%
  \includegraphics[
    width=\linewidth,
    height=3cm,
    keepaspectratio
  ]{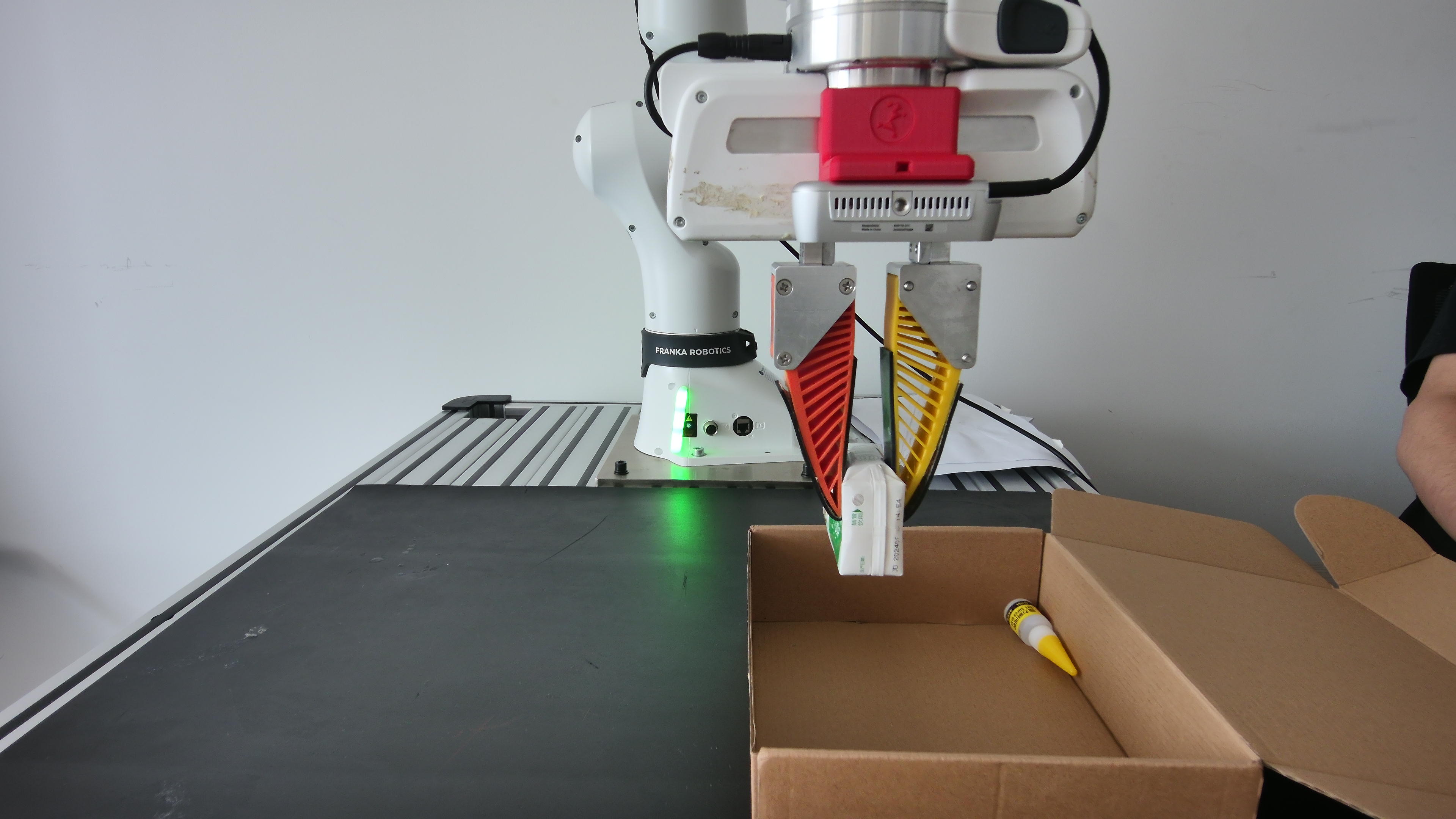}%
}{%
  \fbox{%
    \parbox[c][3cm][c]{
      \dimexpr\linewidth-2\fboxsep-2\fboxrule\relax
    }{\centering Milk task image}%
  }%
}
\par\smallskip
{\small (c) Pick and place milk}
\end{minipage}
\caption{\textbf{Real-robot tasks.}
Three pick-and-place tasks evaluated on a Franka Research 3 robotic arm.}
\label{fig:real-robot-tasks}
\end{figure}

\subsection{Real-Robot Experiments}
\label{sec:real-robot}

\paragraph{Setup and tasks.}
We evaluate on a Franka Research 3 robotic arm using three
pick-and-place tasks involving an apple, a banana, and
a milk container, as shown in Figure~\ref{fig:real-robot-tasks}.
Observations consist of third-person RGB and depth images,
without wrist-camera inputs.
For each task, we collect 30 demonstration trajectories
and fine-tune a separate $\pi_{0.5}$ policy.
Each method is evaluated over 20 trials per task.

\paragraph{Compared methods.}
The fine-tuned $\pi_{0.5}$ baseline, Harness VLA, and CARE-VLA
share the same task-specific policy. Both agentic methods use
GPT-5.5 through Codex CLI with xhigh reasoning.
Harness VLA uses one of CARE-VLA's five reference episodes per
task to form its task-specific memory and derives global memory
from these selected executions. CARE-VLA retains these memories
and constructs its step-level bank from all 15 reference episodes.

\paragraph{Results.}

CARE-VLA achieves 85.0\% success, compared with 73.3\% for
Harness VLA and 53.3\% for the fine-tuned $\pi_{0.5}$ policy.
The 11.7-percentage-point gain over Harness VLA supports
augmenting the original memories with step-level evidence
from the broader reference bank in these real-robot tasks.

\section{Conclusion}

CARE-VLA makes step-level execution experience reusable across
tasks and episodes by supplying context-compatible, primitive-diverse
evidence at each planning decision. Simulation and real-robot
results support its ability to improve a given agentic VLA system
without additional parameter training. Expanding the shared bank
improves performance while the Card remains limited to three records.
Effectiveness depends on memory coverage and retrieval quality;
future work will study adaptive retrieval and reliable memory updates.

\section*{AI Use Statement}
We used generative AI tools to polish the writing and assist in drafting
portions of the manuscript based on content provided by the authors.
All AI-assisted text was reviewed and revised by the authors, who take
full responsibility for the accuracy and integrity of the final manuscript.

\bibliographystyle{iclr2027_conference}
\bibliography{references}

\end{document}